\documentclass{article}
\usepackage{ijcai27}

\usepackage{times}
\usepackage{url}
\usepackage[colorlinks=true,allcolors=black,citecolor=citationblue]{hyperref}
\usepackage[utf8]{inputenc}
\usepackage[small]{caption}
\usepackage{graphicx}
\usepackage{amsmath}
\usepackage{amsthm}
\usepackage{booktabs}
\usepackage{pifont}
\usepackage[table]{xcolor}
\definecolor{methodgray}{HTML}{ECECEC}
\definecolor{citationblue}{HTML}{0055AA}
\newcommand{\scorestyle}{\fontfamily{bch}\fontsize{9}{10.7}\selectfont
  \setlength{\tabcolsep}{3.65pt}\renewcommand{\arraystretch}{1.12}
  \setlength{\aboverulesep}{1.7pt}\setlength{\belowrulesep}{1.7pt}
  \setlength{\heavyrulewidth}{1pt}\setlength{\cmidrulewidth}{0.55pt}\setlength{\lightrulewidth}{0.55pt}
  \captionsetup{labelfont=normalfont,labelsep=bar}}
\DeclareCaptionLabelSeparator{bar}{\enspace\textbar\enspace}
\usepackage{algorithm}
\usepackage{algorithmic}
\usepackage[switch]{lineno}
\title{MeshPrior: Training-Time 3D Supervision for Photorealistic Generation}
\author{%
David~Dongjun~Yang$^{1,*}$\and
Luis~Park$^{1,*}$\and
Amber~Elise~Eikenberry$^{1}$\and
Travis~Jon~Hammond$^{1}$\and\\
Kevin~Villanueva$^{1}$\And
Steven~Hogue$^{1,\dagger}$\\
\affiliations
$^{1}$Woven Solutions\\
\emails
\{\href{mailto:dyang@wovensolutions.com}{dyang},
\href{mailto:lpark@wovensolutions.com}{lpark},
\href{mailto:aeikenberry@wovensolutions.com}{aeikenberry},
\href{mailto:thammond@wovensolutions.com}{thammond},
\href{mailto:kvillanueva@wovensolutions.com}{kvillanueva},
\href{mailto:shogue@wovensolutions.com}{shogue}\}@wovensolutions.com
}
\begin{document}
\emergencystretch=2em
\maketitle
\brokenpenalty=10000
\clubpenalty=10000 \widowpenalty=10000
\begin{abstract}

Fine-tuning a text-to-image model on photographs can make portraits more realistic, but it can also degrade anatomy and image quality. We introduce \textbf{MeshPrior}, a fine-tuning method that uses 3D body geometry only during training. For each training photograph, we fit a body mesh and render it in place of the person, preserving the surrounding scene. The model learns to reconstruct the photograph from this guide and its caption, and a joint loss aligns upper-body joints in the decoded prediction with the mesh. Because the guide already fixes pose and layout, training can focus on fine photographic detail. Unlike pose-controlled generators, MeshPrior needs only a text prompt at inference. In blind pairwise comparisons on 64 FLUX.3 cases, it earned 68.8\% of preference credit for photographic realism against the base model.

\end{abstract}

\section{Introduction}

Diffusion and flow-matching transformers synthesize rich scenes from text \cite{Albergo2023StochasticInterpolants,Zhan2024ConditionalImage}, yet portraits often show waxy skin, synthetic lighting, or awkward limbs \cite{Jia2022HumanImage,HumanPriors,RealGen}. Consider fine-tuning on a portrait of someone angled toward a mirror holding a phone at chest height. The caption may describe the action precisely and still leave out how far the person has turned or which elbow is closer to the camera. Can a model learn these details from a photograph and use them when a new prompt leaves the pose open?

\begin{figure}[!t]
\centering
\includegraphics[width=\linewidth]{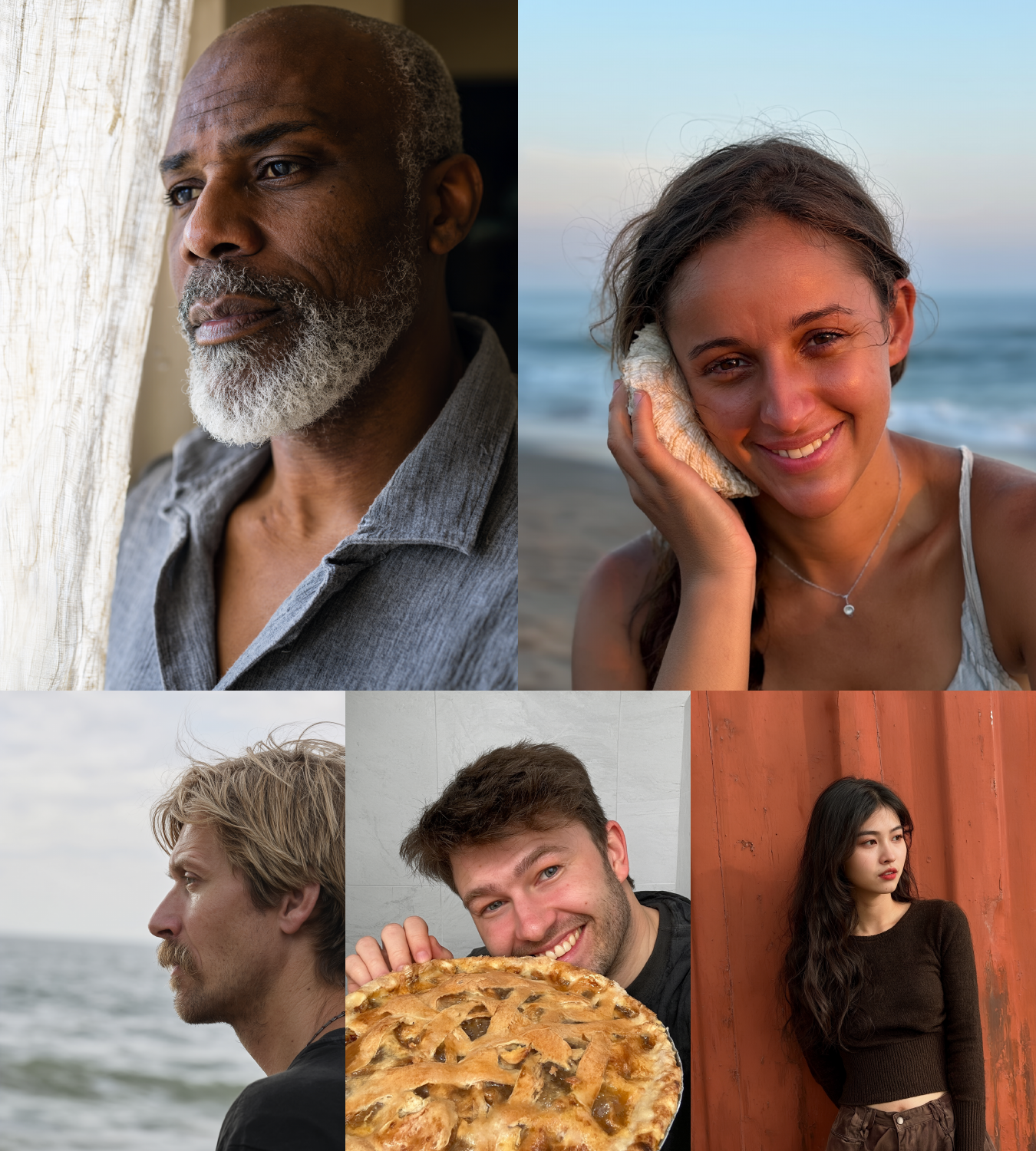}
\caption{Portraits generated from text alone.}
\label{fig:teaser}
\end{figure}

Fine-tuning on photographs can reduce image quality. Previous studies found temporary artifacts during few-shot training~\cite{Wu2026Corruption} and lower quality scores after supervised fine-tuning of two step-distilled generators~\cite{Jiang2026DOPSD}. On our portrait benchmark, caption-only full fine-tuning lowered mean Qwen-Image-Bench (QIB) Quality~\cite{QIBench} from 49.47 to 35.67 on FLUX.3. On \mbox{Ming Image~0.2} the same measure changed from 47.02 to 46.94. This contrast motivated our comparison across backbones.

\begin{figure*}[!t]
\centering
\includegraphics[width=\linewidth]{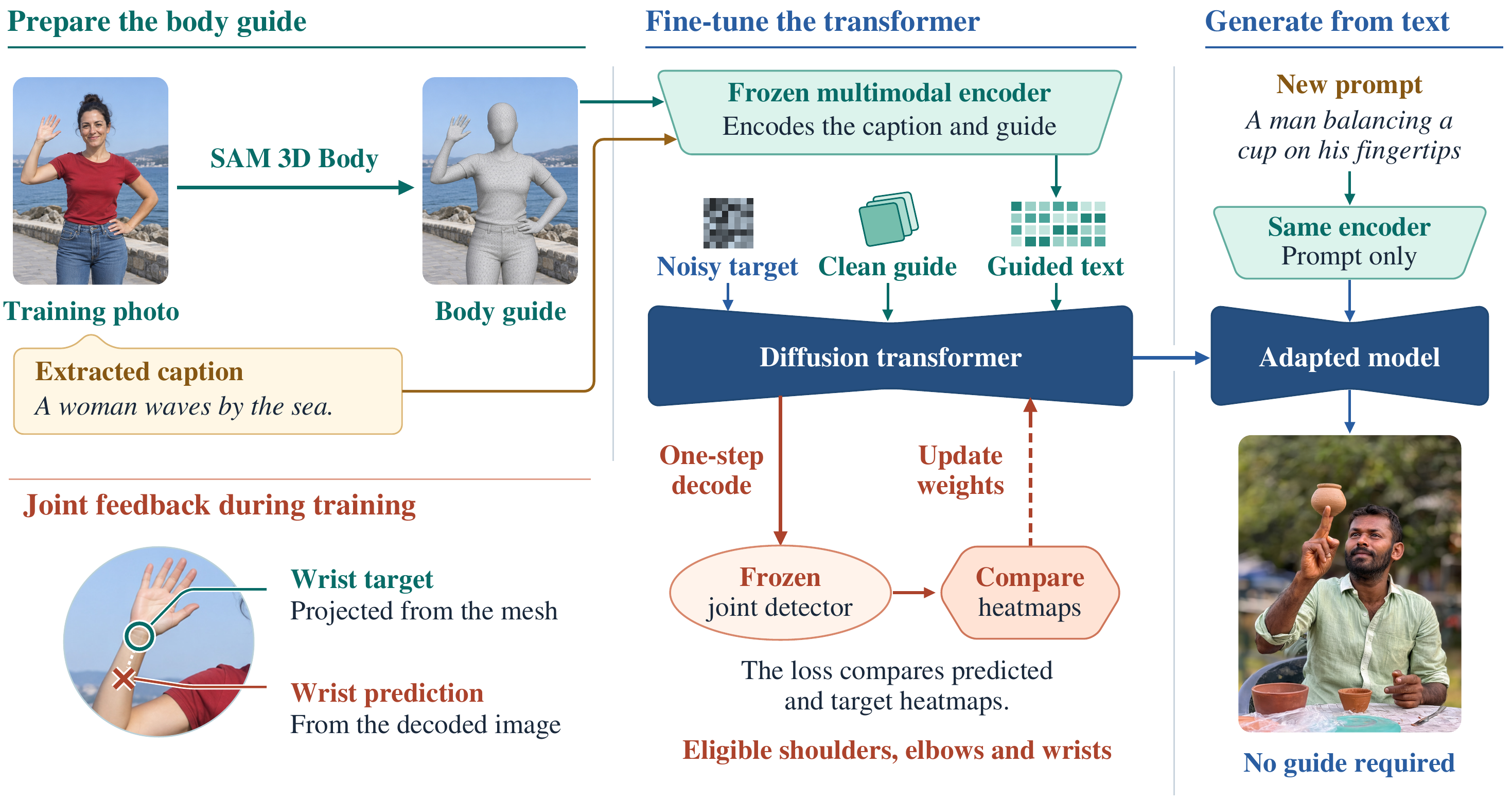}
\caption{\textbf{MeshPrior training and generation.} The mesh guides the transformer and supplies targets for six joints. Generation requires only text. Training images are illustrative and the caption is abbreviated.}
\label{fig:pipeline}
\end{figure*}

Each mesh serves two purposes during training (Figure~\ref{fig:pipeline}). First, we render the fitted mesh in place of the person to create a guide. In the mirror example, the mesh shows how the torso turns and the arm bends, while the background shows where the person stands relative to the mirror. Second, we project the mesh joints onto the image and compare them with joints detected in the model's prediction. Unified generators share weights across image editing and text-to-image synthesis~\cite{OmniGen,DreamOmni}. We test whether those weights retain useful information when we remove the guide at generation time.

Figure~\ref{fig:teaser} shows text-only portraits. We assess realism with paired human judgments. We test the guide, the joint loss and prompt following beyond portraits on \mbox{Ming Image~0.2}~\cite{MingImage} and FLUX.3 Image Klein Base~\cite{FluxKlein}.

\filbreak\noindent Our contributions are as follows.
\begin{itemize}
\item We introduce MeshPrior, a fine-tuning method that increases photographic realism while preserving image composition and human anatomy. The user supplies no pose at inference.
\item We render a body mesh in the original scene and supervise joints on the decoded prediction. Together they anchor the pose, so training can focus on fine details.
\item We design a blind human study that measures photographic realism directly, and we separate the effects of the mesh guide and the joint loss in a controlled study on two backbones.

\end{itemize}
We will release MeshPrior's training code and model weights upon acceptance.

\begin{table}[!t]
\centering
\scorestyle
\setlength{\tabcolsep}{1pt}
\renewcommand{\arraystretch}{1.15}
\newcommand{\yesmark}{\textcolor[HTML]{087747}{\ding{51}}}
\newcommand{\nomark}{\textcolor[HTML]{B32527}{\ding{55}}}
\begin{tabular*}{\linewidth}{@{\extracolsep{\fill}}lcccc@{}}
\toprule
\textbf{Study} & \shortstack{\textbf{2D}\\\textbf{joints}} & \shortstack{\textbf{3D}\\\textbf{model}} & \shortstack{\textbf{Original}\\\textbf{background}} & \shortstack{\textbf{Text-only}\\\textbf{inference}}\\
\midrule
Zhang \emph{et al.}~\shortcite{ControlNetPose} & \yesmark & \nomark & \nomark & \nomark\\
Ju \emph{et al.}~\shortcite{HumanSD} & \yesmark & \nomark & \nomark & \nomark\\
Buchheim \emph{et al.}~\shortcite{SMPLControl} & \yesmark & \yesmark & \nomark & \nomark\\
Wang \emph{et al.}~\shortcite{HumanPriors} & \yesmark & \nomark & \nomark & \yesmark\\
Huang \emph{et al.}~\shortcite{MVHDiff} & \nomark & \yesmark & \nomark & \nomark\\
\midrule
\rowcolor{methodgray}
\textbf{MeshPrior (ours)} & \yesmark & \yesmark & \yesmark & \yesmark\\
\bottomrule
\end{tabular*}
\caption{Geometry and scene context in portrait generation. Text-only inference means that the generator uses no geometric input at inference, even one computed internally.}
\label{tab:prior_methods}
\end{table}

\section{Related Work}

\paragraph{Geometry and Scene Context.}
Spatial controls complement text prompts in image generation \cite{Jia2022HumanImage,Zhan2024ConditionalImage}. They range from 3D edits, depth, and shading cues to learned spatial tokens \cite{Sculpting,ZeST,Cheng2024LearningContinuous}. For portraits, users can supply a skeleton or specify both pose and body shape \cite{ControlNetPose,HumanSD,SMPLControl}. Another approach accepts a prompt alone but estimates a mesh from a sampled training image at inference. It renders the mesh against a blank background \cite{MVHDiff}. Table~\ref{tab:prior_methods} distinguishes this internal use of geometry from generation without a geometric input. MeshPrior preserves the original background and removes the guide after fine-tuning.

\paragraph{Supervision During Fine-Tuning.}
After training, some generators discard the heads used for feature alignment \cite{REPA}, while others retain an extra token \cite{Wu2025RepresentationEntanglement}. Training with reference images and edits can improve prompt alignment in text-only generation \cite{UniFusion}. Pose supervision can weight denoising errors with heatmaps \cite{HumanSD}, align attention with pose features \cite{HumanPriors}, or match latent features to mesh features \cite{MVHDiff}. We compare joint heatmaps detected in the decoded image with targets projected from the mesh. Gradients pass through the frozen decoder \cite{DRaFT,ImageReward}.

\paragraph{Photographic Realism.}
Some distributional metrics track perceived realism poorly~\cite{SteinRealism}. HYPE~\cite{HYPE} asks viewers to distinguish real images from generated ones. We ask which of two generated portraits looks more like a photograph. This question also differs from a general preference judgment~\cite{PickAPic,ImageReward}. Modern preference rubrics can include anatomy and texture alongside composition and color harmony~\cite{HPSPlus}. Broad measures of visual quality can miss errors in color fidelity or temporal consistency~\cite{FangColor,TangSeqBench}. RealGen~\cite{RealGen} also reports different rankings under preference and realism measures. We evaluate photographic appearance separately from prompt alignment and general preference.

\section{Method}
Figure~\ref{fig:pipeline} follows one training photograph through two paths. The rendered mesh guides the transformer, and its projected joints provide targets for the decoded prediction.

\subsection{The Mesh as an Input}
We estimate the body mesh and camera for each training photograph with frozen SAM 3D Body~\cite{SAMBody}. We render the mesh in place of the person, fill any gaps in the background as needed, and neutralize the mesh tint. We call the resulting image the \emph{guide}.

A frozen variational autoencoder (VAE) encodes the guide and the photograph separately. We add noise to the photograph's latent and keep the guide tokens $g$ clean. A frozen multimodal encoder reads the guide alongside the caption to produce caption features $c$. Guided training always uses both $g$ and $c$. Removing the guide changes both the reference tokens and the caption features.

On \mbox{Ming Image~0.2}, we place $g$ before the noisy target $z_\sigma$ and mark the reference tokens with binary masks. The text encoder reads the guide with the caption to provide $c$. On FLUX.3~\cite{FluxKlein}, the guide tokens enter at time zero. Qwen3-VL~\cite{Qwen3VL} reads the guide before the caption, and we keep the caption positions and native padding.

\subsection{Predicting the Photograph}
The transformer predicts velocity along a straight path from the photograph's normalized latent $z$ to noise $\epsilon\sim\mathcal{N}(0,I)$. We draw $\sigma\in[0.02,1]$ from a shifted schedule. Let $z_\sigma$ denote the noisy latent, $v^+$ the target velocity, and $p$ the prediction at target positions. Without a guide, we omit $g$ and compute $c$ from the caption alone.
\begin{equation}
z_\sigma=(1-\sigma)z+\sigma\epsilon,\quad v^+=\epsilon-z,\quad p=v_\theta(z_\sigma,\sigma,c,g).
\end{equation}
Following Contrastive Flow Matching~\cite{ContrastiveFlow}, we pair each of the $N$ examples with a different latent $z_i'$ of the same shape. We draw this latent from the batch when possible and from the corpus otherwise.

Independent noise $\epsilon_i'\sim\mathcal{N}(0,I)$ gives the negative velocity $v_i^-=\epsilon_i'-z_i'$. With $\lambda=0.05$, we~favor predictions closer to the target velocity and farther from the negative.
\begin{equation}
L_{\text{flow}}=\frac{1}{N}\sum_{i=1}^{N}\Big[\operatorname{MSE}(p_i,v_i^+)-\lambda\,\operatorname{MSE}(p_i,v_i^-)\Big].
\end{equation}
\subsection{The Mesh as a Training Target}
To check the pose, we compare two heatmaps for each shoulder, elbow, and wrist. One describes where the mesh places the joint. The other describes where a detector finds it in the predicted image.

\paragraph{Target Heatmaps.} We project the joints into a verified, padded upper-body box. For each supported joint $j$ with finite coordinates inside the box, we center a normalized Gaussian $G_{i,j}$ on the projection. Its standard deviation is two heatmap cells. The eligible set $E$ includes examples with a verified box, at least one valid joint, and $\sigma_i\in[0.15,0.60]$. The box verification step checks agreement on two joints before we apply the training mask (Appendix~A.2).

\paragraph{Predicted Heatmaps.} We use the velocity prediction to estimate the clean latent $\hat{z}_i=z_{\sigma,i}-\sigma_i p_i$. To reduce decoding cost, we use area pooling to limit the long edge to 40 cells. We undo normalization and decode an image with a long edge of at most 640 pixels. Frozen Keypoint R-CNN~\cite{KeypointRCNN} uses the same box directly, skipping region proposals. A spatial softmax converts each predicted heatmap into a distribution $\hat{H}_{i,j}$.

\paragraph{Joint Loss.} We average the cross-entropy (CE) between the two distributions over valid joints. The mask $w_{i,j}$ equals one for valid joints and zero otherwise. We then average the per-image loss $P_i$ over eligible examples and add it to the flow loss.
\begin{equation}
\begin{aligned}
P_i &= \frac{\sum_{j=1}^{6}w_{i,j}\operatorname{CE}(G_{i,j},\hat{H}_{i,j})}{\sum_{j=1}^{6}w_{i,j}},\\
L &= L_{\text{flow}}+\frac{0.02}{|E|}\sum_{i\in E}P_i,
\end{aligned}
\end{equation}
where the joint term is zero when $E$ is empty. All examples contribute to the flow loss. Gradients pass through the frozen detector and decoder to update the transformer.

\paragraph{Text-Only Generation.} At inference, we retain the fine-tuned transformer weights, remove the detector and guide tokens, and replace the guide-aware caption features with text-only embeddings. The user specifies the prompt, image dimensions, and seed.

\subsection{Experimental Conditions}
We compare each backbone (\textbf{Base}) with six adaptations that share photographs, verified captions, batch schedules, negative pairs and contrastive flow loss.

\paragraph{Full Fine-Tuning.} We vary two components independently. \textbf{Plain FT} uses only the caption for conditioning and only the flow loss for training. \textbf{Joint-only} adds the joint loss, while the guide-only condition (\textbf{Pose-off}) adds the guide without the joint loss. \textbf{MeshPrior} uses both.

\filbreak\paragraph{Low-Rank Adaptation.} With the backbone frozen, \textbf{LoRA r16} trains a rank-16 task adapter~\cite{HuLoRA} with the conditioning and loss of Plain FT. For \textbf{Helper LoRA}, we first train our own General helper adapter for each backbone using the same method for \mbox{Ming Image~0.2} and FLUX.3. We keep the helper active but frozen during task training and remove it at inference. We consulted the Fizgig guide~\cite{FizgigGuide} but used neither its software nor its pretrained weights.

\section{Experiments}

\subsection{Training and Generation}
We trained on a proprietary collection of portraits. Full-body images account for 36.5\% of training draws, and 38.8\% show a person interacting with an object (Figure~\ref{fig:training_data}). These categories can overlap.

We used one training seed and ran each adaptation for 201 updates with sharded factored Adafactor~\cite{Adafactor}. We set weight decay to 0.001 and clipped gradients at 1.0. Over the first ten updates, we increased the learning rate linearly to $10^{-6}$ for full fine-tuning and $2\times10^{-5}$ for LoRA. The training logs (Appendix~E) show 12,827 training draws per MeshPrior run across 200 batches of 64 and a final batch of 27. Of these, 3,870 (30.2\%) qualified for joint supervision.

We generated the $1536\times2048$ portraits from text alone, with any helper removed. \mbox{Ming Image~0.2} used 40 steps and true classifier-free guidance of 1. FLUX.3 used 50 Euler steps, guidance 4, and shift 16. We evaluated photographic realism on 64 cases, automated portrait scores on 200 prompts, and transfer on 100 non-portrait prompts.

\begin{figure*}[t]
\centering
\includegraphics[width=\linewidth]{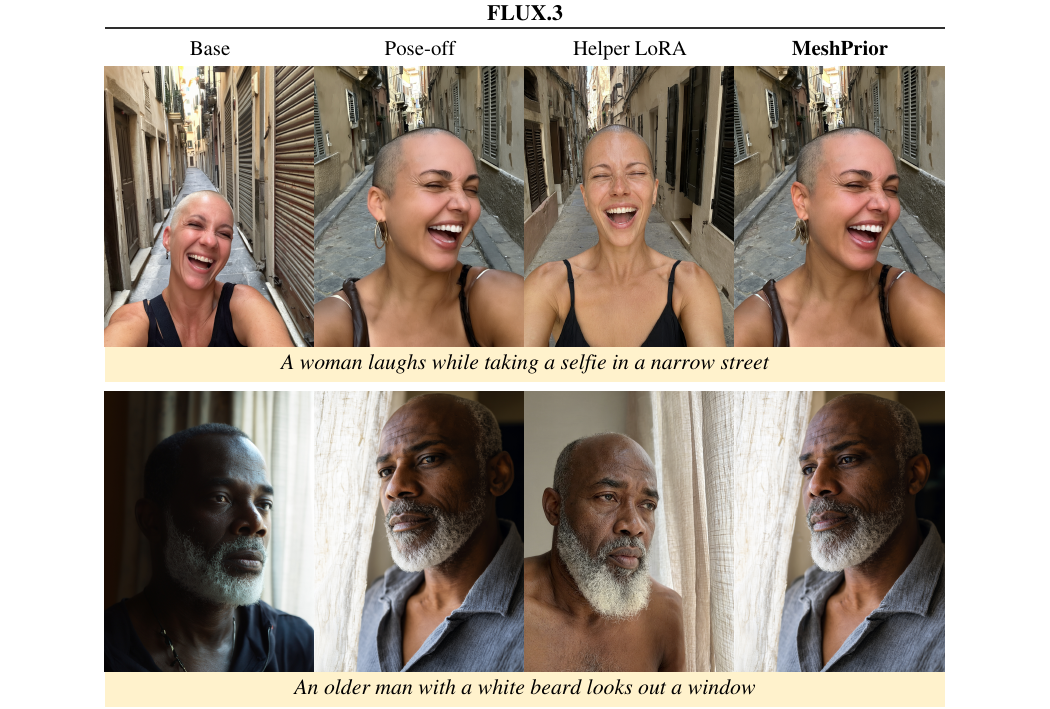}
\caption{\textbf{Text-only portraits ($1536 \times 2048$\,px).} The first column shows FLUX.3 Image Klein Base, and the other three show its adaptations. Each row shares a prompt and seed across all four columns. Pose-off uses the guide without joint loss.}
\label{fig:selfie_comparison}
\end{figure*}

\subsection{Human Judgments of Photographic Realism}
Reviewers answered \emph{``Which image looks more like a camera photograph?''} Each pair shared a prompt and seed. In the four comparisons involving Base, Plain FT, Pose-off and MeshPrior, ten reviewers could enlarge the images but saw neither prompts nor model names. We verified the FLUX.3 outputs for Base, Plain FT and MeshPrior (Appendix~\ref{app:matched}).

The two comparisons involving Pose-off used the same 32-case subset of the 64 cases. Each of the 192 pairs received four ratings, two in each orientation. Of 768 ratings, 756 were usable. We scored wins as 1, ties as 0.5 and losses as 0. We averaged usable ratings within each case and gave each case equal weight. Table~\ref{tab:human_pref} shows how the estimates vary when we reweight cases and reviewers.

MeshPrior earned 68.8\% of preference credit against Base on 64 cases. The comparison with the guide alone was less decisive. MeshPrior earned 60.4\% against Pose-off, but 50 of 127 usable ratings were ties and the sensitivity range included an even split (49.0--71.0\%).

\begin{table}[t]
\centering\scorestyle\renewcommand{\arraystretch}{1.42}
\setlength{\tabcolsep}{0pt}%
\begin{tabular*}{\linewidth}{@{\extracolsep{\fill}}lrrr@{}}
\toprule
Comparison & Cases & Share & Crossed 95\% \\
\midrule
MeshPrior vs.\ Base & 64 & \textbf{68.8\%} & 59.8--77.3\% \\
MeshPrior vs.\ Helper LoRA$^{*}$ & 64 & \textbf{69.9\%} & 58.0--81.0\% \\
MeshPrior vs.\ Pose-off & 32 & \textbf{60.4\%} & 49.0--71.0\% \\
MeshPrior vs.\ Plain FT & 64 & \textbf{99.1\%} & 96.8--99.9\% \\
Pose-off vs.\ Plain FT & 32 & \textbf{97.3\%} & 92.4--99.6\% \\
\bottomrule
\end{tabular*}
\caption{\textbf{Human preference for photographic realism.} Base refers to FLUX.3. Share gives the first method's preference credit. Crossed ranges vary case and reviewer weights. $^{*}$The separate Helper LoRA study reports an archived estimate with incomplete weighting details (Table~\ref{tab:human_full}).}
\label{tab:human_pref}
\end{table}

In a separate comparison on the same 64 cases, ten reviewers rated MeshPrior against Helper LoRA. The archive reports 69.9\% credit for MeshPrior and 251 usable votes out of 256. The exact weighting procedure and whether the same reviewers and protocol were used remain unknown.

\filbreak\paragraph{Comparison with Plain FT.}
MeshPrior earned 99.1\% of preference credit against Plain FT. The guide alone also earned 97.3\% against Plain FT on the 32-case subset. A post~hoc check on the 64 rated cases helps put these large differences in context. Mean QIB Quality was 50.71 for Base, 38.21 for Plain FT and 62.17 for MeshPrior. The comparison with Base therefore gives a clearer measure of improvement over the original generator.

\subsection{Portrait Quality and Preference}
Our portrait benchmark contains 20 prompts in each of ten categories (Table~\ref{tab:prompt_categories} in Appendix~C). We used the same 200 prompts and seeds for all seven conditions on both backbones (Table~\ref{tab:portraits}). Figure~\ref{fig:selfie_comparison} shows two prompts on FLUX.3. We measured quality, aesthetics, and prompt alignment with QIB. Five additional scores estimate human preference \cite{PickAPic,HPS2,HPS3,HPSPlus,ImageReward}. We also report an aesthetic score \cite{Laion} and image--text similarity from two CLIP encoders \cite{Clip}.

We report scores for this curated set of prompts and seeds. We use pointwise 95\% paired bootstrap intervals for documented comparisons within an evaluation. Cross-run differences and factorial interactions are descriptive.

On FLUX.3, mean QIB Quality was 49.47 for Base, 35.67 for Plain FT and 51.59 for MeshPrior. The gain over Plain FT was 15.92 points ($[13.86,18.03]$). The gain over Base was smaller, at 2.12 points ($[0.75,3.52]$). On this panel, all 11 means fell below Base with Plain FT and rose above Base with MeshPrior.

\begin{table*}[t]
\centering
\scorestyle
\resizebox{\linewidth}{!}{%
\begin{tabular}{l*{11}{c}}
\toprule
\textbf{Method} & \multicolumn{3}{c}{\textbf{QIB}} & \multicolumn{6}{c}{\textbf{Preference and aesthetics}} & \multicolumn{2}{c}{\textbf{CLIP} $\times 100$} \\
\cmidrule(lr){2-4}\cmidrule(lr){5-10}\cmidrule(lr){11-12}
& Quality & Aesth. & Align. & PickScore & HPSv2.1$^{*}$ & HPSv3 & HPSv3++ & ImageReward & LAION & B/16 & L/14 \\
\midrule
\multicolumn{12}{l}{\textbf{FLUX.3}} \\
\midrule
Base & \underline{49.47} & 53.63 & 49.02 & 22.07 & 26.85 & 10.27 & 7.54 & 0.957 & 5.44 & 33.73 & 28.80 \\
Plain FT & 35.67 & 35.08 & 40.43 & 20.56 & 23.10 & 5.24 & 2.09 & 0.138 & 5.17 & 31.97 & 27.52 \\
LoRA r16 & 38.77 & 38.85 & 42.34 & 20.88 & 23.61 & 6.33 & 3.17 & 0.266 & 5.18 & 32.09 & 27.44 \\
Helper LoRA & 49.29 & \underline{56.22} & \underline{51.39} & \textbf{22.39} & \textbf{27.73} & \textbf{10.91} & \textbf{8.79} & \textbf{1.200} & \textbf{5.53} & \underline{34.18} & \underline{29.16} \\
Joint-only & 39.16 & 36.54 & 40.02 & 20.64 & 23.42 & 6.18 & 2.59 & 0.176 & 5.16 & 32.26 & 27.38 \\
Pose-off & 48.33 & 53.05 & 49.25 & 22.00 & 26.72 & 9.96 & 7.00 & 1.031 & 5.45 & 33.75 & 28.85 \\
\rowcolor{methodgray}
MeshPrior & \textbf{51.59} & \textbf{57.58} & \textbf{51.90} & \underline{22.21} & \underline{27.21} & \underline{10.55} & \underline{7.97} & \underline{1.068} & \underline{5.50} & \textbf{34.20} & \textbf{29.32} \\
\midrule
\multicolumn{12}{l}{\textbf{\mbox{Ming Image~0.2}}} \\
\midrule
Base & 47.02 & 52.93 & 51.35 & 22.15 & 28.08 & 10.39 & 8.71 & 1.239 & 5.32 & 34.10 & 29.24 \\
Plain FT & 46.94 & 53.71 & \underline{51.97} & 22.13 & 28.10 & 10.34 & 8.60 & 1.263 & 5.31 & \textbf{34.21} & \textbf{29.38} \\
LoRA r16 & 47.19 & 53.30 & 51.60 & 22.15 & 28.16 & 10.44 & 8.68 & 1.259 & 5.32 & 34.04 & 29.29 \\
Helper LoRA & 46.88 & \textbf{54.88} & 51.16 & 22.18 & 28.23 & \underline{10.53} & 8.83 & 1.271 & \underline{5.34} & 34.07 & 29.35 \\
Joint-only & 46.88 & 54.04 & 51.69 & 22.18 & 28.25 & 10.45 & 8.81 & \underline{1.290} & 5.33 & 34.12 & 29.32 \\
Pose-off & \textbf{47.89} & \underline{54.20} & \textbf{52.66} & \underline{22.21} & \underline{28.31} & 10.51 & \underline{8.88} & 1.280 & 5.33 & \underline{34.19} & \underline{29.36} \\
\rowcolor{methodgray}
MeshPrior & \underline{47.57} & 53.88 & 51.40 & \textbf{22.22} & \textbf{28.35} & \textbf{10.61} & \textbf{8.92} & \textbf{1.292} & \textbf{5.36} & 34.16 & 29.21 \\
\bottomrule
\end{tabular}%
}
\caption{\textbf{Portrait benchmark.} We generated 2,800 images at $1536 \times 2048$\,px using 200 matched prompts and seeds per condition. \textbf{Bold} and \protect\underline{underlining} mark the top two unrounded means per backbone. Cross-run comparisons are descriptive. $^{*}$HPSv2.1 and CLIP scores are scaled by 100.}
\label{tab:portraits}
\end{table*}

On \mbox{Ming Image~0.2}, plain fine-tuning barely changed QIB Quality, from 47.02 to 46.94. Relative to plain fine-tuning, MeshPrior gained 0.63 points on QIB Quality (95\% confidence interval $[-0.71,2.01]$) and 0.27 points on HPSv3 ($[0.16,0.39]$). On both backbones, all five preference scores were higher on average for MeshPrior than for Plain FT.

\filbreak\paragraph{Photographic Realism and Overall Preference.}
On FLUX.3, Helper LoRA led MeshPrior on all five preference scores, whereas QIB Quality favored MeshPrior by 2.29 points ($[0.77,3.79]$). The separate human comparison also favored MeshPrior for photographic realism, although its weighting and protocol are not fully documented. These rankings do not measure agreement on individual pairs. A scorer may reward composition or prompt fit even when the other portrait looks more like a photograph. Differences in the evaluation cases could also affect the rankings. On \mbox{Ming Image~0.2}, all five preference scores favored MeshPrior over Helper LoRA. Testing sensitivity to subtle differences requires scoring the same pairs that people judged.

\subsection{Contributions of the Guide and Joint Loss}
\label{sec:ablation_results}
On FLUX.3, the guide alone scored 48.33 on QIB Quality, close to Base at 49.47 (Table~\ref{tab:portraits}). Relative to Plain FT, the guide alone scored 12.66 points higher and the joint loss alone scored 3.49 points higher. These differences are descriptive. The guide combines geometry and scene context. On \mbox{Ming Image~0.2}, the guide alone scored highest, but all four means fell within about one point. Table~\ref{tab:full_contrasts} lists the contrasts and identifies the paired comparisons.

On FLUX.3, adding the joint loss to the guide raised all 11 mean scores. The pointwise 95\% intervals excluded zero for every measure except ImageReward. In the paired comparison, QIB Quality rose by 3.26 points ($[1.85,4.67]$). A separate four-condition evaluation estimated a gain of 1.06 points ($[-0.28,2.38]$). The gains on two further FLUX.3 prompt sets were 0.13 and 0.74 points, with both intervals spanning zero (Appendix~C.1). On \mbox{Ming Image~0.2}, the full method scored 0.32 points below the guide alone in a descriptive comparison.

QIB Aesthetics excludes anatomy. We therefore scored the four fully fine-tuned models on QIB Anatomical Fidelity, which combines facial proportions, skeletal structure, limb articulation, and skin texture (Table~\ref{tab:anatomy}). On FLUX.3, both guided models outscored both unguided models. On both backbones, the intervals for adding joint loss included zero with or without the guide. This composite score does not directly measure how accurately the model places individual joints.

Both runs showed lower flow loss in the last 20-update window than in the first. Joint cross-entropy changed little (\mbox{Figure}~\ref{fig:loss_trajectories}).

\subsection{Prompt Following Beyond Portraits}
We tested whether portrait training changed how well the models followed prompts for objects, scenes, styles, compositions and signs. We generated $1024\times1024$ images for 20 prompts per domain. Compared with Base, MeshPrior changed mean CLIP similarity ($\times100$) by $-0.343$ on FLUX.3 and $-0.049$ on \mbox{Ming Image~0.2}. Both intervals included zero (Table~\ref{tab:retention}). Compared with Plain FT, the gains were $0.943$ ($[0.560,1.348]$) and $0.090$ ($[-0.015,0.198]$), respectively. This pilot leaves open whether portrait training preserves performance on other tasks.

\section{Discussion}

\subsubsection*{Limitations}
We used one proprietary dataset and one training seed per condition. The human study covered 64 cases, with 32 for the two comparisons involving Pose-off. Because the guide combines body geometry and scene context, we cannot isolate how much each contributed to the results.

\subsubsection*{Conclusion}
MeshPrior uses the body geometry and scene of each training photograph to improve text-only portrait generation. On 64 FLUX.3 cases, MeshPrior earned 68.8\% of photographic-realism preference credit against the original generator. The guide alone recovered most of the quality lost with plain fine-tuning. Adding joint supervision improved quality in the main comparison, although the size of this gain varied across evaluations. On \mbox{Ming Image~0.2}, quality changed little. For applications where portraits should look like photographs, our results support measuring photographic realism directly alongside prompt alignment and anatomical fidelity.

\section*{Ethical Statement}

We keep the training portraits, mesh guides and subject identifiers private. We report only aggregate results from pseudonymized ratings of synthetic portraits.

\section*{Contribution Statement}
$^{*}$ These authors contributed equally. $^{\dagger}$ Corresponding author.

\section*{Use of AI}
We used OpenAI products and Gemini~4 Carbon to revise and polish the manuscript.

\clearpage
\bibliographystyle{named}
\bibliography{sources}

\clearpage
\appendix
\setcounter{figure}{0}
\setcounter{table}{0}
\renewcommand{\thefigure}{S\arabic{figure}}
\renewcommand{\thetable}{S\arabic{table}}
\renewcommand{\theHfigure}{supp.\arabic{figure}}
\renewcommand{\theHtable}{supp.\arabic{table}}
\onecolumn
\raggedbottom
\begin{center}
{\Large\bfseries MeshPrior: Training-Time 3D Supervision for Photorealistic Generation\par}
\medskip
{\large\bfseries Supplemental Materials\par}
\end{center}
\setlength{\parskip}{2pt}
\section{Training Data and Implementation}
\subsection{Composition of the Portrait Training Set}
Full-body portraits account for 36.5\% of the training draws. Frontal views account for 64.1\% of draws, and standing is the most common posture. The split between outdoor (50.7\%) and indoor (48.1\%) settings is nearly even. In 38.8\% of the draws, the subject interacts with an object. These percentages describe overlapping attributes. We count training draws (Appendix~E), which can include repeated photographs. The number of distinct subjects and photographs is unknown.

\noindent\begin{minipage}{\linewidth}\captionsetup{type=figure,labelfont=normalfont,labelsep=bar}
\centering
\includegraphics[width=0.835\linewidth]{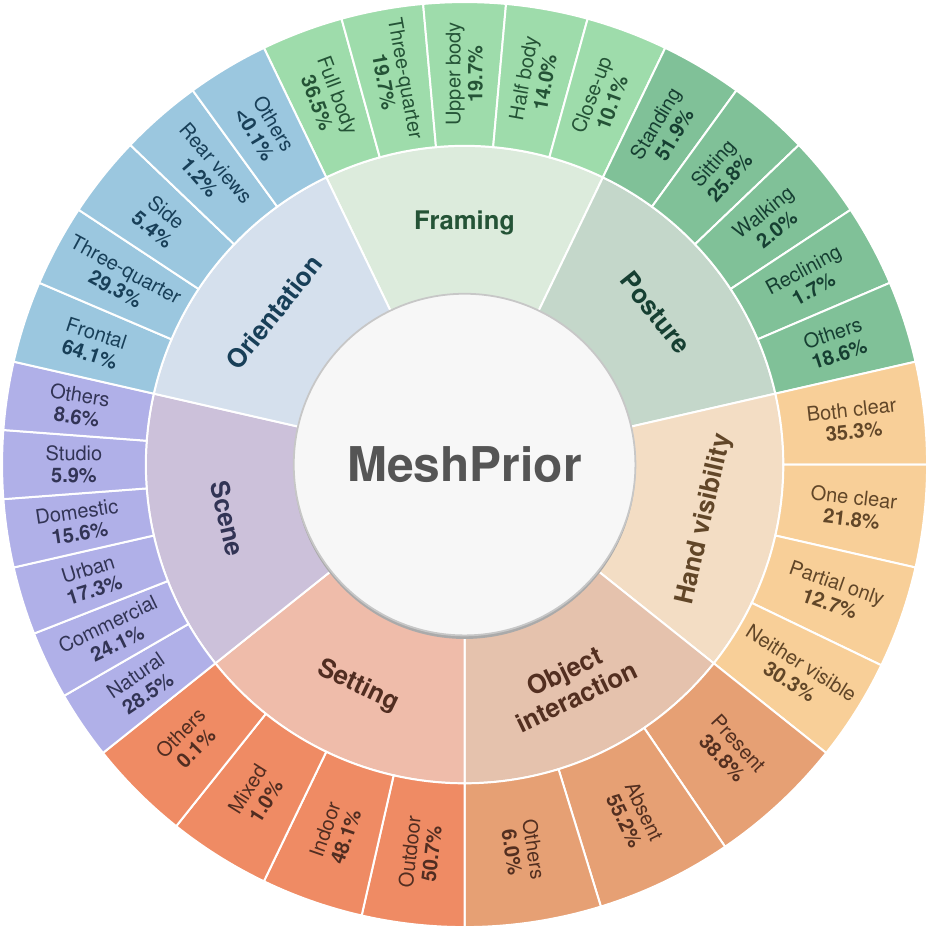}
\caption{\textbf{Composition of the MeshPrior training set.} Each inner sector represents one attribute. Outer sectors show category percentages. Equal sector widths do not represent frequency. Totals may differ from 100\% due to rounding.}
\label{fig:training_data}
\end{minipage}

\paragraph{Category Definitions.} \emph{Others} includes images without a definite label for the attribute. For scene and posture, it also includes the original residual category. For posture, we additionally group crouching, kneeling, jumping, and running under \emph{Others}. Rear views include rear three-quarter views. For hand visibility, \emph{one clear} means the other hand is hidden or partially visible. \emph{Partial only} means at least one hand is partially visible and neither is clear. Hand visibility does not establish which joints qualified for supervision.

\clearpage
\subsection{Image Preparation and Joint Targets}

We prepare guides at $\sim 1$ megapixel with the same aspect ratio as the source image. We either use the rendered guide directly or fill gaps in the scene with a mask before neutralizing the mesh tint. We verify the regions intended to stay unchanged and keep the original training target.

We draw a box using the 1st and 99th percentiles of the projected mesh vertices. We clip the box and require a minimum side length of 30 pixels. Keypoint R-CNN prefiltering requires IoU $\ge 0.4$, confidence $\ge 0.7$, and agreement on at least two joints within $7.5\%$ of the box diagonal. We pad the box by $8\%$ on each side. During training, we use this fixed box directly and skip region proposals. We supervise supported joints with finite coordinates inside the box using Gaussian targets with a standard deviation of 2 heatmap cells.

\subsection{Optimization and Adapters}
For uniform $k\in\{0,\dots,999\}$ and $a_k=1-k/1000$, the unweighted shifted noise schedule for $z_\sigma=(1-\sigma)z+\sigma\epsilon$ with $\epsilon\sim\mathcal{N}(0,I)$ defines
\[
b_k=\frac{e^{0.8}}{e^{0.8}+a_k^{-1}-1},\quad \sigma_k=1-\frac{0.98(1-b_k)}{1-b_{999}}.
\]
We train with a single seed. For each example, we draw a negative of the same shape from the batch when available and from the corpus otherwise. Across two ranks, we divide the flow loss by the total number of examples and the joint loss by the number of eligible examples. We train both backbones on two H200s.

For the LoRA conditions, we freeze the backbone and train rank-16 adapters on the query, key, value, and output projections. We use alpha 16, scale 1, and zero dropout. The frozen helper may cover additional layers. Gradients still pass through those layers to earlier task adapters. We export only the task adapters.

The \mbox{Ming Image~0.2} task adapter covers 128 projections and has 16,777,216 trainable parameters. The FLUX.3 task adapter has 172 registered projections, 152 active in text-only generation, and 14,942,208 active parameters. We trained the two General helpers separately using the same procedure. For FLUX.3, we trained the rank-64 helper for 350 updates before freezing it for task training.

\section{Human Judgments of Photographic Realism}\label{app:human}

Ten reviewers judged 192 pairs in four fixed-order blocks comparing Base, Plain FT, Pose-off, and MeshPrior. They could enlarge images and answered \emph{``Which image looks more like a camera photograph?''} without prompts or model names. Each pair appeared twice per orientation (756/768 judgments usable). 

Both Pose-off comparisons used the same 32 cases drawn by hashing case IDs from the 64 cases (original human sampling frame and draw seed unavailable). Base, Plain FT, and MeshPrior ran on matched hardware per case. For Pose-off, the comparator ran on the same H200 host in 15 cases, another H200 in eight, and a B200 in nine.

For the four comparisons without Helper LoRA, we drew 20,000 case resamples with ratings fixed. We also report central 95\% sensitivity ranges from 50,000 draws of independent Dirichlet(1,...,1) weights on cases and reviewer seats.

In the Helper LoRA comparison, ten reviewers rated 64 pairs. The archive reports 251 usable votes out of 256 and documents 20,000 draws for crossed resampling only. The precise weighting and whether the protocol matched the other comparisons remain unverified.

\noindent\begin{minipage}{\linewidth}\captionsetup{type=table}
\centering
\scorestyle
\resizebox{\linewidth}{!}{%
\begin{tabular}{llrrrrrrrrrr}
\toprule
\multicolumn{2}{c}{\textbf{Comparison}} & \multicolumn{6}{c}{\textbf{First-model preference and sensitivity}} & \multicolumn{4}{c}{\textbf{Individual ratings}} \\
\cmidrule(lr){1-2}\cmidrule(lr){3-8}\cmidrule(lr){9-12}
First model & Comparator & Cases & Share & Case 95\% CI & Crossed 95\% & LOO range & Agree. & Wins & Losses & Ties & Unusable \\
\midrule\midrule
MeshPrior & Base & 64 & \textbf{68.8\%} & 62.0--75.4\% & 59.8--77.3\% & 67.4--71.0\% & 54.4\% & 159 & 64 & 31 & 2 \\
MeshPrior & Helper LoRA & 64 & \textbf{69.9\%} & 62.0--77.1\% & 58.0--81.0\% & 67.6--71.7\% & 63.0\% & 164 & 67 & 20 & 5 \\
MeshPrior & Pose-off & 32 & \textbf{60.4\%} & 52.5--68.2\% & 49.0--71.0\% & 58.2--63.4\% & 46.9\% & 52 & 25 & 50 & 1 \\
MeshPrior & Plain FT & 64 & \textbf{99.1\%} & 97.7--100.0\% & 96.8--99.9\% & 98.8--99.5\% & 98.2\% & 249 & 2 & 0 & 5 \\
Pose-off & Plain FT & 32 & \textbf{97.3\%} & 94.5--99.2\% & 92.4--99.6\% & 96.7--98.4\% & 92.2\% & 119 & 2 & 3 & 4 \\
\bottomrule
\end{tabular}%
}
\caption{\textbf{Human preference for photographic realism.} For the four comparisons without Helper LoRA, we weight cases equally and split ties. For Helper LoRA we report archived estimates. Intervals vary cases alone or both cases and reviewers. LOO omits one reviewer at a time. Agree.\ measures pairwise agreement within cases.}
\label{tab:human_full}
\end{minipage}\par

\clearpage

\subsection{Verification of the Rated Portraits}\label{app:matched}
All 192 Base, Plain FT, and MeshPrior PNGs matched the ballot hashes after metadata removal and re-encoding. We verified prompts and seeds. We generated all 192 images using FLUX.3. We linked archived QIB grades by source image hash. Mean Naturalness scores were 34.06, 10.62, and 72.50 respectively. Material Texture scores were 67.81, 43.12, and 86.25. Reviewers did not report reasons for their choices. This verification covers those three conditions only.

\section{Portrait Benchmark}\label{app:shared200}

\noindent\begin{minipage}{\linewidth}\captionsetup{type=table}
\centering\small
\begin{tabular*}{0.92\linewidth}{@{\extracolsep{\fill}}lrlr@{}}
\toprule
\textbf{Category} & \textbf{Prompts} & \textbf{Category} & \textbf{Prompts}\\
\midrule
Portrait & 20 & Self-contact & 20\\
Selfie & 20 & Candid & 20\\
Mirror selfie & 20 & Low light & 20\\
Full body & 20 & Camera angle and distance & 20\\
Hand--object interaction & 20 & Spatial composition & 20\\
\bottomrule
\end{tabular*}
\caption{\textbf{Portrait benchmark prompts.} The ten categories contain 20 prompts each, for a total of 200.}
\label{tab:prompt_categories}
\end{minipage}\par\smallskip

We use $11$ automated measures. Qwen-Image-Bench Q-Judger (QIB) scores Quality, Aesthetics, and Alignment. Only Aesthetics excludes the anatomical fidelity item. We omit Real-world Fidelity throughout. The remaining measures are PickScore \cite{PickAPic}, HPSv2.1, HPSv3, HPSv3++, ImageReward \cite{ImageReward}, LAION Aesthetic, and CLIP similarity with ViT-B/16 and ViT-L/14.

We resized images whose long edge exceeded $1024$\,px to $1024\times1024$ using Lanczos without padding. We used Q-Judger (\texttt{1b77ff8}, revision \texttt{8ab1fb4}) with the official thinking templates and greedy BF16 SDPA decoding. We set the seed to $42$, the repetition penalty to $1.05$, and the token limit to $4096$. We mapped grades $0,1,2$ to $0,60,100$ and skipped inapplicable items. Grader settings may differ across runs. We treat differences across grading runs as descriptive.

\noindent\begin{minipage}{\linewidth}\captionsetup{type=table}
\centering
\scorestyle
\resizebox{\linewidth}{!}{%
\begin{tabular}{l*{9}{c}}
\toprule
\textbf{Condition or contrast} & \multicolumn{3}{c}{\textbf{Qwen-Image-Bench}} & \multicolumn{5}{c}{\textbf{Preference Scorers}} & \textbf{CLIP $\times 100$} \\
\cmidrule(lr){2-4}\cmidrule(lr){5-9}\cmidrule(lr){10-10}
& Quality & Aesth. & Align. & PickScore & HPSv2.1$^{*}$ & HPSv3 & HPSv3++ & ImageReward & ViT-B/16 \\
\midrule
\multicolumn{10}{l}{\textbf{FLUX.3 Image Klein Base}} \\
\midrule
Plain FT & 35.67 & 35.08 & 40.43 & 20.56 & 23.10 & 5.24 & 2.09 & 0.138 & 31.97 \\
Joint-only & 39.16 & 36.54 & 40.02 & 20.64 & 23.42 & 6.18 & 2.59 & 0.176 & 32.26 \\
Pose-off & \underline{48.33} & \underline{53.05} & \underline{49.25} & \underline{22.00} & \underline{26.72} & \underline{9.96} & \underline{7.00} & \underline{1.031} & \underline{33.75} \\
\rowcolor{methodgray}
MeshPrior & \textbf{51.59} & \textbf{57.58} & \textbf{51.90} & \textbf{22.21} & \textbf{27.21} & \textbf{10.55} & \textbf{7.97} & \textbf{1.068} & \textbf{34.20} \\
\cmidrule(lr){1-10}
Joint-only $-$ Plain FT & $+3.49$ & $+1.46$ & $-0.41$ & $+0.08$ & $+0.33$ & $+0.94$ & $+0.49$ & $+0.038$ & $+0.29$ \\
Pose-off $-$ Plain FT & $+12.66$ & $+17.97$ & $+8.82$ & $+1.43$ & $+3.62$ & $+4.72$ & $+4.91$ & $+0.892$ & $+1.78$ \\
MeshPrior $-$ Pose-off$^{\dagger}$ & $+3.26$ & $+4.54$ & $+2.65$ & $+0.21$ & $+0.50$ & $+0.59$ & $+0.97$ & $+0.037$ & $+0.45$ \\
MeshPrior $-$ Plain FT$^{\dagger}$ & $+15.92$ & $+22.50$ & $+11.47$ & $+1.64$ & $+4.12$ & $+5.31$ & $+5.88$ & $+0.930$ & $+2.23$ \\
Interaction & $-0.23$ & $+3.08$ & $+3.06$ & $+0.13$ & $+0.17$ & $-0.35$ & $+0.48$ & $0.000$ & $+0.15$ \\
\midrule
\multicolumn{10}{l}{\textbf{\mbox{Ming Image~0.2}}} \\
\midrule
Plain FT & 46.94 & 53.71 & \underline{51.97} & 22.13 & 28.10 & 10.34 & 8.60 & 1.263 & \textbf{34.21} \\
Joint-only & 46.88 & \underline{54.04} & 51.69 & 22.18 & 28.25 & 10.45 & 8.81 & \underline{1.290} & 34.12 \\
Pose-off & \textbf{47.89} & \textbf{54.20} & \textbf{52.66} & \underline{22.21} & \underline{28.31} & \underline{10.51} & \underline{8.88} & 1.280 & \underline{34.19} \\
\rowcolor{methodgray}
MeshPrior & \underline{47.57} & 53.88 & 51.40 & \textbf{22.22} & \textbf{28.35} & \textbf{10.61} & \textbf{8.92} & \textbf{1.292} & 34.16 \\
\cmidrule(lr){1-10}
Joint-only $-$ Plain FT & $-0.06$ & $+0.33$ & $-0.28$ & $+0.05$ & $+0.15$ & $+0.12$ & $+0.21$ & $+0.027$ & $-0.09$ \\
Pose-off $-$ Plain FT & $+0.95$ & $+0.49$ & $+0.70$ & $+0.07$ & $+0.21$ & $+0.17$ & $+0.28$ & $+0.017$ & $-0.03$ \\
MeshPrior $-$ Pose-off & $-0.32$ & $-0.32$ & $-1.26$ & $+0.02$ & $+0.04$ & $+0.10$ & $+0.04$ & $+0.011$ & $-0.02$ \\
MeshPrior $-$ Plain FT$^{\dagger}$ & $+0.63$ & $+0.18$ & $-0.57$ & $+0.09$ & $+0.25$ & $+0.27$ & $+0.33$ & $+0.029$ & $-0.05$ \\
Interaction & $-0.26$ & $-0.65$ & $-0.99$ & $-0.03$ & $-0.11$ & $-0.02$ & $-0.16$ & $-0.016$ & $+0.07$ \\
\bottomrule
\end{tabular}%
}
\caption{\textbf{Guide and joint loss on the portrait benchmark.} Bold marks the highest mean per backbone and metric, and underlining marks the second highest. Plain FT uses neither component, Joint-only adds joint loss, Pose-off adds the guide, and MeshPrior uses both. The four conditions share the same 200 prompts and seeds, $1536 \times 2048$ resolution, and flow loss ($\lambda=0.05$). Differences and interactions use unrounded means. The joint loss weight is $0.02$. Unmarked contrasts are descriptive. $^{\dagger}$Paired comparisons within an evaluation use 95\% bootstrap intervals ($10{,}000$ draws). $^{*}$HPSv2.1 and CLIP ViT-B/16 scores are scaled by 100. See Table~\ref{tab:portraits} for LAION Aesthetic and CLIP ViT-L/14.}
\label{tab:full_contrasts}
\end{minipage}\par

\clearpage
\subsection{Additional Prompt Sets}
We compared MeshPrior and Pose-off on two additional FLUX.3 prompt sets. We resampled prompt families $20{,}000$ times for each comparison. On $128$ development pairs from $64$ families, the QIB Quality difference was $+0.13$ ($[-1.07,1.34]$). On $64$ families derived from RealBench \cite{RealGen}, it was $+0.74$ ($[-0.35,1.84]$). We used two wordings and two seeds for RealBench and omitted its official Detector-Scoring and Arena-Scoring procedures. Only some comparisons have independent replications.

\subsection{Anatomical Fidelity}
We evaluated the four full fine-tuning conditions on each backbone. On FLUX.3 the intervals for adding the guide exclude zero both with and without joint loss. For the joint loss itself, the intervals include zero on both backbones (Table~\ref{tab:anatomy}).

\noindent\begin{minipage}{\linewidth}\captionsetup{type=table}
\centering
\scorestyle
\setlength{\tabcolsep}{6.0pt}
\begin{tabular}{lrrrr}
\toprule
\textbf{Condition or contrast} & \textbf{$n$} & \textbf{FLUX.3 mean / $\Delta$ [95\% CI]} & \textbf{$n$} & \textbf{\mbox{Ming Image~0.2} mean / $\Delta$ [95\% CI]} \\
\midrule\midrule
Plain FT & 196 & $+13.57\;[+9.59, +17.76]$ & 194 & $+30.72\;[+25.46, +36.08]$ \\
Joint-only & 196 & $+14.29\;[+10.10, +18.78]$ & 194 & $+28.45\;[+23.51, +33.51]$ \\
Pose-off & 193 & $+25.91\;[+20.83, +30.98]$ & 192 & $+29.79\;[+24.58, +35.00]$ \\
\rowcolor{methodgray}
MeshPrior & 192 & $+26.88\;[+21.67, +32.29]$ & 193 & $+29.22\;[+24.04, +34.51]$ \\
\midrule
Joint-only $-$ Plain FT & 190 & $+1.05\;[-1.89, +4.11]$ & 190 & $-2.32\;[-6.42, +1.79]$ \\
Pose-off $-$ Plain FT & 190 & $+13.26\;[+8.11, +18.42]$ & 190 & $-0.63\;[-5.16, +3.89]$ \\
MeshPrior $-$ Joint-only & 190 & $+13.05\;[+8.11, +18.00]$ & 190 & $+1.26\;[-3.26, +5.68]$ \\
MeshPrior $-$ Pose-off & 190 & $+0.84\;[-3.26, +4.95]$ & 190 & $-0.42\;[-4.42, +3.47]$ \\
Interaction & 190 & $-0.21\;[-5.26, +4.84]$ & 190 & $+1.89\;[-4.11, +7.89]$ \\
\bottomrule
\end{tabular}
\caption{\textbf{QIB Anatomical Fidelity (0--100).} Of 1,600 portraits resized to $1024 \times 1024$\,px with Lanczos, 1,550 were applicable. Base and the LoRA variants were not scored. Paired contrasts use 190 complete cases per backbone.}
\label{tab:anatomy}
\end{minipage}\par\smallskip

\section{Generalization Beyond Portraits}
We generated $1024\times1024$ images from text alone with matched prompts and seeds. GenEval~\cite{GenEval} supplied objects and compositions, DPG-Bench~\cite{ELLA} supplied scenes, and we wrote prompts for styles and signs.

Qwen3-VL-4B graded images blind to the method. All responses parsed. We applied prerequisite checks and averaged per-image scores across prompts. On the same signs we scored exact matches after normalizing Tesseract~5.3.4 output and separately evaluated the vision-language model's transcription of prominent text.

\noindent\begin{minipage}{\linewidth}\captionsetup{type=table}
\centering
\scorestyle
\setlength{\tabcolsep}{10pt}\renewcommand{\arraystretch}{0.99}
\resizebox{\linewidth}{!}{\begin{tabular}{l*{7}{c}}
\toprule
\textbf{Method} & \multicolumn{4}{c}{\textbf{Visual checks (\%)}} & \multicolumn{2}{c}{\textbf{Text accuracy (\%)}} & \textbf{CLIP} \\
\cmidrule(lr){2-5}\cmidrule(lr){6-7}\cmidrule(lr){8-8}
& Objects & Scenes & Styles & Composition & Exact OCR & Prominent & B/16 $\times 100$ \\
\midrule\midrule
\multicolumn{8}{l}{\textbf{\textit{FLUX.3 Image Klein Base}}} \\
Base & 87.5 & 82.0 & \textbf{100.0} & 70.4 & \textbf{10.0} & \textbf{95.0} & \textbf{34.81} \\
Plain FT & 87.5 & 77.9 & \textbf{100.0} & 62.1 & 5.0 & 85.0 & 33.53 \\
LoRA r16 & 82.5 & 80.6 & 98.3 & 65.4 & \textbf{10.0} & \textbf{95.0} & 33.84 \\
Helper LoRA & 87.5 & 82.4 & \textbf{100.0} & \textbf{70.8} & \textbf{10.0} & 90.0 & 34.57 \\
\rowcolor{methodgray}
MeshPrior & \textbf{95.0} & \textbf{83.3} & \textbf{100.0} & 67.1 & \textbf{10.0} & 90.0 & 34.47 \\
\midrule
\multicolumn{8}{l}{\textbf{\textit{\mbox{Ming Image~0.2}}}} \\
Base & \textbf{97.5} & \textbf{85.9} & 98.3 & 94.2 & 50.0 & \textbf{95.0} & 35.65 \\
Plain FT & \textbf{97.5} & 84.7 & 98.3 & 94.2 & \textbf{55.0} & 90.0 & 35.52 \\
LoRA r16 & \textbf{97.5} & 85.7 & 98.3 & 94.2 & 40.0 & \textbf{95.0} & \textbf{35.67} \\
Helper LoRA & \textbf{97.5} & 85.6 & 98.3 & 94.2 & 45.0 & \textbf{95.0} & 35.64 \\
\rowcolor{methodgray}
MeshPrior & \textbf{97.5} & 84.6 & \textbf{100.0} & \textbf{95.4} & 50.0 & \textbf{95.0} & 35.61 \\
\bottomrule
\end{tabular}}
\par\smallskip
\setlength{\tabcolsep}{5pt}\begin{tabular}{p{\dimexpr.34\linewidth-10pt\relax}>{\centering\arraybackslash}p{\dimexpr.32\linewidth-10pt\relax}>{\centering\arraybackslash}p{\dimexpr.34\linewidth-10pt\relax}}
\toprule
\textbf{Paired CLIP difference} & \textbf{FLUX.3 Image Klein Base} & \textbf{\mbox{Ming Image~0.2}} \\
\midrule
Plain FT $-$ Base & $-1.286\;[-1.828,-0.780]$ & $-0.138\;[-0.260,-0.023]$ \\
MeshPrior $-$ Base & $-0.343\;[-0.750,+0.041]$ & $-0.049\;[-0.162,+0.059]$ \\
\rowcolor{methodgray}
MeshPrior $-$ Plain FT & $+0.943\;[+0.560,+1.348]$ & $+0.090\;[-0.015,+0.198]$ \\
\bottomrule
\end{tabular}
\caption{\textbf{Prompt following beyond portraits.} Bold marks the best means per run (20 prompts per domain). CLIP covers 100 prompts, nine truncated. The lower panel uses unrounded means. Intervals use 10,000 paired prompt resamples (95\%, pointwise).}
\label{tab:retention}
\end{minipage}\par

\clearpage
\setlength{\parskip}{2pt}
\section{Training Dynamics}
In each MeshPrior run, the batch sizes sum to 12,827 training draws. Of these, 3,870 met the joint supervision criteria, including the noise window. The two histories have identical eligible counts at every update. We plot ten consecutive 20-update averages for updates 1--200. Between updates 1--20 and 181--200, mean flow loss fell from $0.0737$ to $0.0339$ for FLUX.3 and from $0.2755$ to $0.2642$ on \mbox{Ming Image~0.2} (Figure~\ref{fig:loss_trajectories}). Mean joint cross-entropy ranged from $6.77$ to $6.95$ and $7.37$ to $7.51$ nats, respectively. These losses alone cannot establish whether generated poses improved.

\noindent\begin{minipage}{\linewidth}\captionsetup{type=figure}
\centering
% The panel titles inside figure-4.pdf are reversed, so they are relabeled here.
\begingroup\setlength{\unitlength}{\linewidth}%
\begin{picture}(1,0.55)%
\put(0,0){\includegraphics[width=\linewidth]{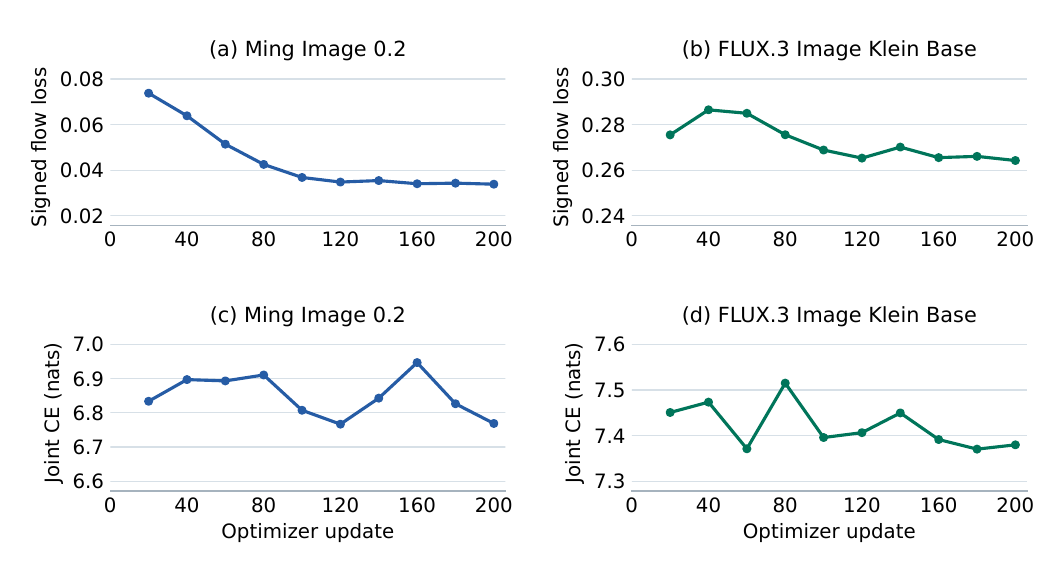}}%
\put(0.293,0.4899){\makebox(0,0)[b]{\fboxsep=0pt\colorbox{white}{\makebox[2.3in]{\rule[-3pt]{0pt}{13pt}\fontfamily{phv}\fontsize{10}{10}\selectfont (a) FLUX.3 Image Klein Base}}}}%
\put(0.790,0.4899){\makebox(0,0)[b]{\fboxsep=0pt\colorbox{white}{\makebox[2.3in]{\rule[-3pt]{0pt}{13pt}\fontfamily{phv}\fontsize{10}{10}\selectfont (b) Ming Image 0.2}}}}%
\put(0.293,0.2371){\makebox(0,0)[b]{\fboxsep=0pt\colorbox{white}{\makebox[2.3in]{\rule[-3pt]{0pt}{13pt}\fontfamily{phv}\fontsize{10}{10}\selectfont (c) FLUX.3 Image Klein Base}}}}%
\put(0.790,0.2371){\makebox(0,0)[b]{\fboxsep=0pt\colorbox{white}{\makebox[2.3in]{\rule[-3pt]{0pt}{13pt}\fontfamily{phv}\fontsize{10}{10}\selectfont (d) Ming Image 0.2}}}}%
\end{picture}\endgroup
\caption{\textbf{MeshPrior training losses.} Each point averages 20 updates of 64 examples each. The curves end at update 200 and exclude the final partial batch. The lower panels show joint cross-entropy before weighting by $0.02$. Vertical scales vary.}
\label{fig:loss_trajectories}
\end{minipage}\par\smallskip

\end{document}